\documentclass{article} % For LaTeX2e
\usepackage{iclr2027_conference,times}
\usepackage{graphicx}
\usepackage{amssymb}
\usepackage{multirow}
\usepackage{marvosym}
\usepackage{amsmath,amsfonts,bm}

\def\eqref#1{equation~\ref{#1}}
\def\1{\bm{1}}

\DeclareMathAlphabet{\mathsfit}{\encodingdefault}{\sfdefault}{m}{sl}
\SetMathAlphabet{\mathsfit}{bold}{\encodingdefault}{\sfdefault}{bx}{n}

\usepackage{hyperref}
\usepackage{url}
\usepackage{booktabs}
\iclrfinalcopy 

\title{ST-JEPA: JEPA-Enhanced Temporal Scene–Trajectory Representation Learning for End-to-End Autonomous Driving}

\author{\bfseries
Cheng Chi\textsuperscript{1, 3, *} \quad
Yun Wang\textsuperscript{2, *} \quad
Kaixin Xiong\textsuperscript{1, 3} \quad
Jiayi Guan\textsuperscript{1, 3} \\
\bfseries
Zhenxin Zhu\textsuperscript{1, 3} \quad
Guang Chen\textsuperscript{1, 3} \quad
Hangjun Ye\textsuperscript{1, 3} \quad
Xin Yang\textsuperscript{2, \Letter} \quad
Bing Wang\textsuperscript{1, 3, $\dagger$ \Letter} \\[2mm]
\mdseries
\textsuperscript{1}Xiaomi EV \quad
\textsuperscript{2}Huazhong University of Science and Technology \quad \\
\mdseries
\textsuperscript{3}Beijing Key Laboratory of Intelligent Driving Foundation Models and Simulation\\
}

\begin{document}

\maketitle
\fancyhead[L]{}
\renewcommand{\headrulewidth}{0pt}
\begingroup
\renewcommand{\thefootnote}{}
\begin{NoHyper}
\footnotetext{
\textsuperscript{*} Equal contribution,
\textsuperscript{\dag} Project leader,
\textsuperscript{\Letter} Corresponding author.
}
\end{NoHyper}
\endgroup

\begin{abstract}

End-to-end autonomous driving requires compact representations that preserve planning-relevant spatial and temporal context. A common design in recent ViT-based E2E planners is to introduce trajectory queries only after visual feature extraction, which limits the interaction between planning intent and visual representation learning during encoding. 
Meanwhile, in compact-token variants, scene tokens typically receive auxiliary supervision without direct self-supervision on their latent representations.
To address these limitations, we present \textbf{ST-JEPA}, a temporal scene--trajectory representation learning framework with two key designs: scene--trajectory encoding and JEPA-enhanced representation learning. First, ST-JEPA injects camera-aware scene tokens and ego-conditioned trajectory tokens directly into the visual encoder, enabling them to interact with image patches throughout feature extraction. Interleaved temporal global-register attention further aggregates cross-frame context and propagates the updated representations through subsequent backbone blocks. Second, ST-JEPA incorporates joint-embedding predictive learning through two complementary mechanisms. An online scene--trajectory JEPA objective predicts compact scene and
trajectory representations from masked observations, using targets
produced by an EMA teacher from unmasked inputs. This training-only objective provides latent self-supervision directly at the compact planning bottleneck.
In parallel, we adapt JEPA pretraining to driving videos and integrate the resulting spatiotemporal latent features into the planner memory by projecting them into the token space and fusing them with the native scene representation.
ST-JEPA achieves state-of-the-art performance on NAVSIM-v1, NAVSIM-v2, and the closed-loop HUGSIM benchmark, with systematic ablations validating the effectiveness of the proposed scene--trajectory encoding, temporal interaction, and JEPA-based representation learning. The code will be made publicly available.

\end{abstract}

\section{Introduction}

End-to-end (E2E) autonomous driving aims to directly predict future trajectories from sensor observations and ego states. A key challenge is to learn visual representations that preserve planning-relevant spatial and temporal context while remaining compact enough for efficient trajectory generation and scoring. A common design in recent ViT-based E2E planners is to introduce trajectory queries only after visual feature extraction~\citep{kirby2026driving,wang2026drive}, which limits the interaction between planning intent and visual representation learning during encoding. Compact-token planners such as DrivoR~\citep{kirby2026driving} address the computational cost of multi-camera visual features by compressing them into a small set of camera-aware scene tokens for downstream planning. Despite its effectiveness, DrivoR uses a primarily single-frame visual representation and optimizes its compact scene tokens mainly through downstream trajectory and scoring objectives, without direct self-supervision on their latent representations.

To address these limitations, we present ST-JEPA, a JEPA-enhanced temporal scene--trajectory encoding framework for end-to-end planning. At the input of each frame-camera stream, ST-JEPA jointly injects camera-aware scene tokens and ego-conditioned trajectory tokens as prefix tokens. These tokens participate in the standard visual encoding process and interact with image patches inside the visual backbone. Rather than extracting frame-level tokens and fusing them after the backbone, ST-JEPA interleaves temporal fusion with visual encoding. At selected backbone depths, scene and trajectory tokens from the same camera are grouped across historical frames and updated through temporal global-register attention. The updated tokens are then written back to their original frame-camera positions and passed through the remaining backbone blocks. This in-backbone, per-camera temporal fusion allows the compact planning representation to combine camera identity, historical context, and ego-conditioned planning information.

The second design enhances the compact planning representation with JEPA
through two complementary mechanisms. First, an online scene--trajectory
JEPA objective uses masked visual observations to predict the current-frame
features of both scene and trajectory tokens generated by an
exponential-moving-average teacher from unmasked visual inputs.
This training-only objective provides latent self-supervision directly
at the compact planning bottleneck, without pixel-level reconstruction
or additional inference-time computation. In parallel, we adapt JEPA
pretraining to driving videos and integrate the resulting spatiotemporal
latent features into the planner memory by projecting and aggregating
them into compact scene tokens and fusing them with the task-adapted
scene representation. This pretrained feature branch remains active at
inference and provides driving-domain visual priors complementary to the
task-adapted representation. Finally, we introduce a low-resolution visual
prompt for both JEPA paths, supplying complementary coarse spatial cues
during latent representation learning.

Overall, ST-JEPA unifies temporal scene--trajectory encoding with JEPA-based representation learning within a compact planning interface. By combining in-backbone temporal interaction, token-level latent supervision, and driving-video feature transfer, it learns a planning-oriented representation that is both temporally informed and directly aligned with downstream trajectory generation. Our contributions are summarized as follows:

1.  We present ST-JEPA, a JEPA-enhanced temporal scene--trajectory representation learning framework that aligns compact visual encoding with end-to-end planning.

2.  We introduce a temporal scene--trajectory encoder that injects camera-aware scene tokens and ego-conditioned trajectory tokens into the visual backbone, and performs per-camera temporal fusion inside the backbone through global-register attention.

3. We develop two complementary JEPA mechanisms: an online
scene--trajectory JEPA objective that provides latent supervision directly
to the compact planning tokens, and a driving-video V-JEPA~2 branch that
projects and aggregates pretrained spatiotemporal features into additional
scene tokens for planner memory.

4.  We establish state-of-the-art performance in the reported benchmark comparisons: ST-JEPA reaches 94.85/95.37 PDMS on NAVSIM-v1 under the 85k and 103k training regimes, 91.8 EPDMS on NAVSIM-v2 Test, and 51.9 RC-Avg with 43.9 HD-Avg zero-shot on HUGSIM. Controlled ablations further validate the effectiveness of the proposed
temporal encoding and complementary JEPA mechanisms.

\section{Related work}

\subsection{Compact Scene Representations and Planning Queries for End-to-End Driving}

End-to-end (E2E) autonomous driving maps sensor observations, ego state, and route context to a future ego trajectory. A central design question is how to expose rich visual observations to a planner without the cost of dense intermediate representations. Existing methods use different interfaces: UniAD~\citep{hu2023planning} organizes perception and planning around shared queries, VAD~\citep{jiang2023vad} and SparseDrive~\citep{sun2025sparsedrive} use vectorized or sparse scene elements, and proposal-centric methods such as iPad~\citep{guo2026ipad} and DiffusionDrive~\citep{liao2025diffusiondrive} organize computation around candidate trajectories. These designs improve the structure or flexibility of planning, but often retain task-specific intermediate representations or introduce trajectory queries after visual feature extraction.

Perception-free planners instead compress image features into a small set of scene tokens consumed by a trajectory generator and/or scorer. DrivoR~\citep{kirby2026driving} makes this interface explicit with camera-aware register tokens, which summarize each camera before lightweight trajectory-generation and scoring decoders. This substantially reduces downstream computation while preserving planning-relevant context. However, its registers are formed before trajectory queries are introduced, its observations are processed primarily frame by frame, and its compact scene tokens are optimized mainly through trajectory and scoring objectives. These limitations motivate compact representations in which planning information and temporal context can participate directly in visual encoding.

\subsection{Temporal Modeling and Driving World Models}

Temporal modeling in driving systems can be characterized by how information from multiple frames is combined and what compact representation is maintained for planning. BEVFormer~\citep{li2024bevformer} uses spatial cross-attention and temporal self-attention to propagate camera features into a temporally aligned BEV representation. StreamPETR~\citep{wang2023exploring} instead adopts object-centric temporal modeling, maintaining a memory of object queries and propagating sparse instance-level representations across frames. These approaches establish two representative interfaces for temporal fusion: dense scene-level features and object-centric memory.

Planning-oriented models extend temporal representations toward end-to-end decision making. UniAD~\citep{hu2023planning} shares a temporally enriched BEV representation across perception, prediction, and planning tasks. DriveWorld~\citep{min2024driveworld} learns a memory-based 4D representation from multi-camera videos during pretraining, while World4Drive~\citep{zheng2025world4drive} combines observations in a physical latent encoder to support intention-aware trajectory selection. Together, these methods show that temporal information can improve planning when it is retained in a structured scene, object, or latent representation rather than treated as independent single-frame features.

ST-JEPA places this interaction inside the visual backbone: same-camera scene and trajectory tokens are updated at selected depths before continuing through later blocks. This differs from memory, BEV, and object-query-based interfaces while retaining the compact scene-token interface of the planner.

\subsection{JEPA-Based Predictive Representation Learning for Driving}

Joint-Embedding Predictive Architectures (JEPAs) predict target embeddings rather than pixels. I-JEPA~\citep{assran2023self} establishes this principle for images, V-JEPA~\citep{bardes2024revisiting} extends it to video, and V-JEPA 2~\citep{assran2025v} demonstrates transfer to visual understanding, future prediction, and planning. This family provides semantic and temporal supervision in feature space while avoiding generative reconstruction.

Driving methods use JEPA with different targets and roles. Drive-JEPA~\citep{wang2026drive} adapts V-JEPA to driving videos and transfers its representation to an E2E planner with multimodal trajectory distillation. 

ST-JEPA extends driving-video JEPA with an online objective at the compact planning bottleneck and an inference-time driving-video feature branch. The former provides training-only token-level latent supervision, while the latter supplies complementary driving-domain features.

\begin{figure*}[t]
    \centering
    \includegraphics[width=\textwidth]{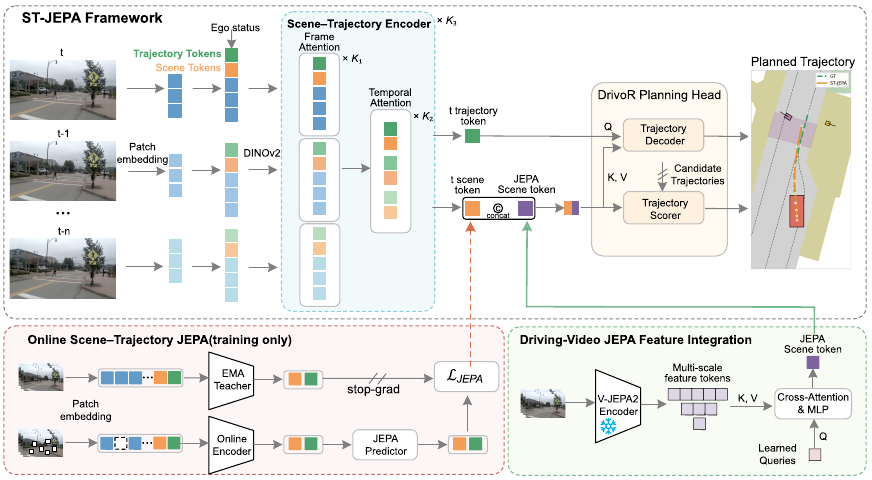}
    \caption{
    \textbf{Overview of ST-JEPA.}
ST-JEPA performs in-backbone temporal scene--trajectory encoding to construct a compact planning representation.
A training-only scene--trajectory JEPA objective provides latent supervision, while a driving-domain-adapted V-JEPA~2 branch introduces complementary spatiotemporal features.
The resulting representation is consumed by the original DrivoR planner.
    }
    \label{fig:framework}
\end{figure*}

\section{Method}
\label{sec:method}

\subsection{Framework Overview}
\label{sec:method-overview}
As illustrated in Fig.~\ref{fig:framework}, ST-JEPA is a compact-token end-to-end planner built on the DrivoR~\citep{kirby2026driving} planning interface. Given a temporal sequence of multi-camera observations, the ego state, and route-conditioned inputs, it constructs a temporal scene--trajectory representation and uses the original DrivoR trajectory decoder and scorer to generate and rank candidate ego trajectories. Our changes are confined to representation construction and JEPA supervision; the downstream planning interface and objectives remain unchanged.

Let $I_{t-T+1:t}$ denote $T$ observed frames from $N$
cameras. We use $\tau\in\{1,\ldots,T\}$ to index frames
within the input sequence, where $\tau=T$ corresponds
to the current time step $t$.
The temporal encoder processes the complete temporal sequence, while the planner consumes only the tokens associated with the latest frame. ST-JEPA consists of (i) a temporal scene--trajectory encoder, (ii) a training-only scene--trajectory JEPA objective, and (iii) a driving-domain-adapted V-JEPA 2~\citep{assran2025v} scene-token branch.

\subsection{Temporal Scene--Trajectory Encoder}
\label{sec:temporal-encoder}
For camera $n$, the encoder maintains $K_s$ learnable scene tokens, $S_n^{(0)}\in\mathbb{R}^{K_s\times D_b}$, where $D_b$ is the visual-backbone width. It also constructs $K_q$ trajectory tokens from learnable queries, the current ego state $s_t$, and a camera embedding:
\begin{equation}
Q_{\tau,n}^{(0)}=Q_0+\operatorname{reshape}\!\left(\phi(s_t)\right)+E_n .
\end{equation}
Here, $Q_0\in\mathbb{R}^{K_q\times D_b}$ denotes
the learnable trajectory queries, $\phi$ projects
the ego state to $K_qD_b$ dimensions, and $E_n$
identifies the camera.
The same planning-conditioned token structure is instantiated for every observed frame. Scene and trajectory tokens are concatenated with image patches before the first visual block, so both token types participate in visual feature formation rather than being introduced only after image encoding.

To fuse time inside the backbone, ST-JEPA inserts temporal global-register attention after selected visual blocks. For camera $n$ at depth $l$, tokens from all frames are collected as
\begin{equation}
X_n^{(l)}\in\mathbb{R}^{T(K_s+K_q)\times D_b}.
\end{equation}
A learnable temporal position embedding and self-attention update $X_n^{(l)}$ independently for each camera. The updated tokens are written back to their original frame-camera locations and continue through the remaining visual blocks. This preserves camera identity while allowing corresponding scene and trajectory tokens to exchange information across time.

After the backbone neck, tokens are projected to planner dimension $D$ and form $Z_{1:T}^{s}=\{Z_{\tau,n}^{s}\}$ and $Z_{1:T}^{q}=\{Z_{\tau,n}^{q}\}$. The planner selects the latest-frame representations:
\begin{equation}
Z_t^s=\operatorname{select}_{\tau=T}(Z_{1:T}^{s}),\qquad
Z_t^q=\operatorname{select}_{\tau=T}(Z_{1:T}^{q}).
\end{equation}
The scene tokens $Z_t^s$ provide visual memory for the action-conditioned planner. A lightweight split/projection layer expands $Z_t^q$ into the fixed number of proposal tokens required by the original DrivoR~\citep{kirby2026driving} trajectory decoder. Consequently, the decoder and scorer keep their original interfaces and planning losses, while the temporal observations have already influenced the current compact planning representation.

\subsection{JEPA-Based Representation Enhancement}
\label{sec:jepa-enhancement}
ST-JEPA uses JEPA in two complementary ways. The first regularizes the task-adapted compact scene--trajectory representation during training. The second transfers complementary spatiotemporal features learned from driving videos.

\subsubsection{Training-Only Scene--Trajectory JEPA}
Trajectory supervision is sparse relative to the visual information in the input sequence. We therefore apply a JEPA objective directly to the compact scene--trajectory representation consumed by the planner. The online encoder $E_\theta$ receives a masked sequence, while an EMA teacher $E_{\bar\theta}$ receives the unmasked sequence. Because both token types are formed by interacting with the patch sequence inside the backbone, masked positions are retained to preserve the pretrained token layout. For a patch position $i$,
\begin{equation}
\widetilde p_i=
\begin{cases}
p_i, & i\notin\mathcal{M},\\
 e_{\rm mask}, & i\in\mathcal{M},
\end{cases}\qquad
\widetilde q_j=
\begin{cases}
q_j+\bar q_j^{\rm lr}, & j\in\mathcal{T}_{\rm lr},\\
q_j, & j\notin\mathcal{T}_{\rm lr}.
\end{cases}
\end{equation}
Here, $\mathcal{M}$ is the selected patch-mask set and $\mathcal{T}_{\rm lr}$ is a sampled subset of target-token positions. The low-resolution prompt is obtained by downsampling the image, applying the corresponding embedding, and projecting it to the target-token dimension. ST-JEPA uses one target-token prompt design across its two JEPA paths. During pretraining, the planning representation path forms target tokens inside the encoder and injects the prompt during encoder-side processing; the driving-video representation path forms target tokens at the predictor interface and injects the prompt there. In both pretraining paths, the prompt is added to only a subset of target tokens, with reported coverage approximately $|\mathcal{T}_{\rm lr}|/|\mathcal{T}|\approx0.7$, rather than to all positions.

For the latest frame, the online and teacher representations retain both token types:
\begin{equation}
U_t=\operatorname{select}_{\tau=T}\!\left(E_\theta(\widetilde I_{t-T+1:t},s_t)\right),
\end{equation}
\begin{equation}
V_t=\operatorname{sg}\!\left[\operatorname{select}_{\tau=T}\!\left(E_{\bar\theta}(I_{t-T+1:t},s_t)\right)\right].
\end{equation}
The teacher is updated by exponential moving average,
\begin{equation}
\bar\theta\leftarrow\mu\bar\theta+(1-\mu)\theta .
\end{equation}
A lightweight predictor $P_\psi$ maps the online scene--trajectory tokens to the teacher-token space using learnable target tokens and self-attention. The teacher tokens are targets only and are not supplied to the predictor:
\begin{equation}
\widehat V_t=P_\psi(U_t),\qquad
\mathcal{L}_{\rm JEPA}=\frac{1}{MD}\left\|\widehat V_t-\operatorname{LN}(V_t)\right\|_1,
\end{equation}
where $M=N(K_s+K_q)$ and $D$ is the planner feature dimension. Unlike pixel reconstruction or dense patch prediction, this loss directly regularizes the compact scene--trajectory representation used for planning. The predictor and EMA teacher are removed at inference.

\subsubsection{Driving-Video Feature Integration}
The second path adapts a V-JEPA 2~\citep{assran2025v} encoder on driving videos and converts its multi-scale spatiotemporal features into a compact scene-token memory. Let $F_l^{\rm VJ}$ denote the feature sequence from scale or backbone depth $l$. Each scale is projected to the planner dimension and receives a scale embedding:
\begin{equation}
\widetilde F_l=W_lF_l^{\rm VJ}+e_l,\qquad
\widetilde F^{\rm VJ}=\operatorname{concat}_{l=1}^{L}(\widetilde F_l).
\end{equation}
A learnable query bank $Q_0^{\rm VJ}\in\mathbb{R}^{K_{\rm VJ}\times D}$
attends to the projected multi-scale memory through a V-JEPA~2
query aggregation module to produce a fixed number of V-JEPA~2
scene tokens:
\begin{equation}
Z^{\rm VJ}_{\rm scene}=\operatorname{QueryAgg}(Q_0^{\rm VJ},\widetilde F^{\rm VJ}).
\end{equation}
The low-resolution prompt is used only during V-JEPA 2 pretraining and is not part of the inference-time query aggregation shown here. The resulting V-JEPA 2 scene tokens and the task-adapted scene memory are given source embeddings and fused as
\begin{equation}
F_t^{\rm ST}=Z_t^s+e_{\rm ST},\qquad
F^{\rm VJ}=Z^{\rm VJ}_{\rm scene}+e_{\rm VJ},\qquad
Z_t^{\rm mem}=\operatorname{concat}(F_t^{\rm ST},F^{\rm VJ}).
\end{equation}
The adapted V-JEPA 2 encoder is frozen; the multi-scale projections, query bank, query aggregation, and source embeddings are learned by the planner. This branch therefore contributes a compact, fixed-size scene representation rather than directly appending all dense video tokens.

\subsection{Planning and Training Objective}
\label{sec:training-objective}
During training, the online branch is evaluated on the masked temporal sequence and the EMA branch on the corresponding unmasked temporal sequence. The planning heads use the current-frame representation, while the JEPA loss supplies an additional latent-level constraint. The current-frame scene memory and trajectory-derived proposal tokens are passed to the unchanged DrivoR~\citep{kirby2026driving} trajectory decoder and scorer. The final objective is
\begin{equation}
\mathcal{L}=\mathcal{L}_{\rm plan}+\lambda_{\rm JEPA}\mathcal{L}_{\rm JEPA},
\end{equation}
where $\mathcal{L}_{\rm plan}$ denotes the original proposal and trajectory-scoring losses. During inference, the input temporal sequence is encoded once, the latest-frame tokens are selected, and the decoder ranks the resulting candidate trajectories. The training-only JEPA predictor and EMA teacher are absent; when enabled, the frozen driving-video encoder remains in the inference path.

\section{Experiments}
\subsection{Experimental Setup}

We evaluate on NAVSIM-v1~\citep{dauner2024navsim} and the standard NAVSIM-v2~\citep{cao2025pseudo} Test protocol using the public \texttt{navtest} split; zero-shot transfer is additionally measured on the closed-loop HUGSIM benchmark~\citep{zhou2025hugsim}. NAVSIM-v1 uses 85k-sample \texttt{navtrain} and 103k-sample \texttt{trainval} training settings, while ablations use \texttt{navtrain}. We report the benchmark sub-metrics and the Predictive Driver Model Score (PDMS)~\citep{dauner2024navsim},
\begin{equation}
\mathrm{PDMS} = \mathrm{NC}\cdot \mathrm{DAC}\cdot
\frac{5(\mathrm{EP}+\mathrm{TTC})+2\mathrm{C}}{12}.
\end{equation}

We compare with published camera-only planners and DrivoR~\citep{kirby2026driving}. Published values are reference comparisons because sensors, splits, evaluator versions, and auxiliary supervision can differ; reproduced DrivoR and ST-JEPA ablations share the same code and evaluation pipeline. 

\subsection{Main Results on NAVSIM-v1}
\label{sec:navsim-v1}

We evaluate NAVSIM-v1~\citep{dauner2024navsim} on the public
\texttt{navtest} split using the PDMS metric. The main comparison reports
the benchmark sub-metrics: no-at-fault collision (NC), drivable-area
compliance (DAC), time-to-collision compliance (TTC), comfort (C), and
ego progress (EP), with results summarized in
Table~\ref{tab:navsim-v1}. The training-data column identifies the reported
NAVSIM-v1 training scale; ``--'' denotes a non-learned baseline or human
reference without a training split. For rows where only PDMS was reported,
the sub-metrics are shown as ``--'' rather than inferred. The
DrivoR~\citep{kirby2026driving} rows are reported results under the listed
training-data settings, including the 85k result of 93.13 PDMS. Since
published methods may use different implementations, evaluator versions,
or auxiliary supervision, the table should be interpreted as a reference
comparison rather than a strictly controlled reproduction.

\begin{table}[t]
\centering
\caption{
NAVSIM-v1 results on \texttt{navtest}.
Training data are specified as reported in the respective papers.
Higher is better for all metrics.
The best results among learning-based methods are shown in bold,
including ties. The human driver is included for reference only.
}
\label{tab:navsim-v1}

\scriptsize
\resizebox{\linewidth}{!}{
\begin{tabular}{llrrrrrr}
\hline
Method & Training data & NC & DAC & TTC & C & EP & \textbf{PDMS} \\
\hline

PDM-Closed~\citep{dauner2023parting}
& -- & 94.60 & 99.80 & 86.90 & 99.90 & 89.90 & 89.10 \\

Human driver~\citep{dauner2024navsim}
& -- & 100.00 & 100.00 & 100.00 & 99.90 & 87.50 & 94.80 \\

RAP-DINO~\citep{feng2026rap}
& 10$\times$ navtrain
& 99.10 & 98.90 & 96.70 & \textbf{100.00} & 90.30 & 93.80 \\

\hline

Ego-stat. MLP~\citep{dauner2024navsim}
& Trainval 103k
& 93.00 & 77.30 & 83.60 & \textbf{100.00} & 62.80 & 65.60 \\

UniVLA~\citep{wang2026unified}
& Trainval 103k
& 96.90 & 91.10 & 91.70 & 96.70 & 76.80 & 81.70 \\

DrivingGPT~\citep{chen2025drivinggpt}
& Trainval 103k
& 98.90 & 90.70 & 94.90 & 95.60 & 79.70 & 82.40 \\

UniAD~\citep{hu2023planning}
& Trainval 103k
& 97.80 & 91.90 & 92.90 & \textbf{100.00} & 78.80 & 83.40 \\

LTF~\citep{chitta2022transfuser}
& Trainval 103k
& 97.40 & 92.80 & 92.40 & \textbf{100.00} & 79.00 & 83.80 \\

PARA-Drive~\citep{weng2024drive}
& Trainval 103k
& 97.90 & 92.40 & 93.00 & 99.80 & 79.30 & 84.00 \\

DriveX-S~\citep{shi2025drivex}
& Trainval 103k
& 97.50 & 94.00 & 93.00 & \textbf{100.00} & 79.70 & 84.50 \\

World4Drive~\citep{zheng2025world4drive}
& Trainval 103k
& 97.40 & 94.30 & 92.80 & \textbf{100.00} & 79.90 & 85.10 \\

DRAMA~\citep{yuan2024drama}
& Trainval 103k
& 98.00 & 93.10 & 94.80 & \textbf{100.00} & 80.10 & 85.50 \\

VADv2~\citep{chen2024vadv2}
& Trainval 103k
& 98.10 & 94.80 & 94.30 & \textbf{100.00} & 80.60 & 86.20 \\

PRIX~\citep{wozniak2026prix}
& Trainval 103k
& 98.10 & 96.30 & 94.10 & \textbf{100.00} & 82.30 & 87.80 \\

DiffusionDrive~\citep{liao2025diffusiondrive}
& Trainval 103k
& 98.20 & 96.20 & 94.70 & \textbf{100.00} & 82.20 & 88.10 \\

DIVER~\citep{song2025breaking}
& Trainval 103k
& 98.50 & 96.50 & 94.90 & \textbf{100.00} & 82.60 & 88.30 \\

DriveVLA-W0~\citep{li2026drivevla}
& Trainval 103k
& 98.70 & 99.10 & 95.30 & 99.30 & 83.30 & 90.20 \\

ReCogDrive~\citep{xiong2026recogdrive}
& Trainval 103k
& 97.90 & 97.30 & 94.90 & \textbf{100.00} & 87.30 & 90.80 \\

Hydra-MDP++~\citep{li2025hydra}
& Trainval 103k
& 98.60 & 98.60 & 95.10 & \textbf{100.00} & 85.70 & 91.00 \\

iPad~\citep{guo2026ipad}
& Trainval 103k
& 98.60 & 98.30 & 94.90 & \textbf{100.00} & 88.00 & 91.70 \\

DriveSuprim~\citep{yao2026drivesuprim}
& Trainval 103k
& 98.60 & 98.60 & 95.50 & \textbf{100.00} & 91.30 & 93.50 \\

Drive-JEPA~\citep{wang2026drive}
& Trainval 103k
& 99.10 & 98.20 & 96.20 & 99.90 & 91.40 & 93.70 \\[2.5pt]

\multirow{2}{*}{DrivoR~\citep{kirby2026driving}}
& Train 85k
& 98.93 & 98.35 & 96.25 & \textbf{100.00} & 89.92 & 93.13 \\

&
Trainval 103k
& 99.00 & 98.90 & 96.70 & \textbf{100.00} & 90.00 & 93.70 \\

\cmidrule(lr){2-2}

\multirow{2}{*}{\textbf{ST-JEPA (Ours)}}
& Train 85k
& 99.07 & 98.84 & 96.41 & \textbf{100.00} & 93.22 & 94.85 \\

&
Trainval 103k
& \textbf{99.22} & \textbf{99.19} & \textbf{96.74}
& \textbf{100.00} & \textbf{93.59} & \textbf{95.37} \\

\hline
\end{tabular}
}
\end{table}

Under the corresponding training-data settings, ST-JEPA achieves
94.85 and 95.37 PDMS on NAVSIM-v1 with 85k and 103k training
samples, respectively, outperforming the reported DrivoR~\citep{kirby2026driving}
results by 1.72 and 1.67 points.
These consistent improvements across both training scales
demonstrate the effectiveness of the proposed scene--trajectory
encoding and JEPA-based representation learning.

\subsection{Main Results on NAVSIM-v2 Test}
\label{sec:navsim-v2-test}

Following Drive-JEPA~\citep{wang2026drive}, we evaluate ST-JEPA under the
standard NAVSIM-v2 test protocol.
As shown in Table~\ref{tab:navsim-v2-test}, ST-JEPA
achieves the highest EPDMS among the compared methods
at 91.8, outperforming DrivoR (90.5) by 1.3 points.
ST-JEPA also achieves the best results in NC, DAC,
DDC, EP, and TTC, demonstrating strong performance
in safety, rule compliance, and driving efficiency.

{
\begin{table*}[t]
\centering
\caption{Standard NAVSIM-v2 test results. Higher is better.}
\label{tab:navsim-v2-test}
\scriptsize
\resizebox{\textwidth}{!}{
\begin{tabular}{lrrrrrrrrrr}
\hline
Method & NC & DAC & DDC & TL & EP & TTC & LK & HC & EC & \textbf{EPDMS} \\
\hline
LTF~\citep{chitta2022transfuser} & 96.9 & 89.9 & 97.8 & 99.7 & 87.1 & 95.4 & 92.7 & 98.3 & 87.2 & 76.7 \\
VADv2~\citep{chen2024vadv2} & 97.3 & 91.7 & 98.2 & \textbf{99.9} & 77.6 & 92.7 & 66.0 & \textbf{100.0} & \textbf{97.4} & 76.6 \\
DiffusionDrive~\citep{liao2025diffusiondrive} & 98.2 & 95.9 & 99.4 & 99.8 & 87.5 & 97.3 & 96.8 & 98.3 & 87.7 & 84.5 \\
Hydra-MDP++~\citep{li2025hydra} & 98.5 & 98.5 & 99.5 & 99.7 & 87.4 & 97.9 & 95.8 & 98.2 & 75.7 & 85.6 \\
DriveSuprim~\citep{yao2026drivesuprim} & 98.4 & 98.6 & 99.6 & 99.8 & 90.5 & 97.8 & 97.0 & 98.3 & 78.6 & 87.1 \\
DriveVLA-W0~\citep{li2026drivevla} & 98.5 & 99.1 & 98.0 & 99.7 & 86.4 & 98.1 & 93.2 & 97.9 & 58.9 & 86.1 \\
ReCogDrive~\citep{xiong2026recogdrive} & 98.3 & 95.2 & 99.5 & 99.8 & 87.1 & 97.5 & 96.6 & 98.3 & 86.5 & 83.6 \\
DriveWorld-VLA~\citep{liu2026driveworld} & 98.6 & 99.1 & 99.6 & 99.8 & 87.4 & 97.9 & 97.0 & 97.8 & 78.6 & 86.8 \\
Drive-JEPA~\citep{wang2026drive} & 98.4 & 98.6 & 99.1 & 99.8 & 88.4 & 97.8 & \textbf{97.6} & 97.9 & 84.8 & 87.8 \\
DrivoR~\citep{kirby2026driving} & 99.2 & 99.0 & 99.7 & 99.6 & 89.6 & 98.7 & 95.6 & 98.0 & 73.9 & 90.5 \\
\textbf{ST-JEPA (Ours)} & \textbf{99.4} & \textbf{99.4} & \textbf{99.8} & 99.4 & \textbf{92.4} & \textbf{99.0} & 96.7 & 97.5 & 70.3 & \textbf{91.8} \\
\hline
\end{tabular}
}
\end{table*}
}

\subsection{Ablation Studies}

We use the matched 85k setting for all ablations and keep the planner, optimizer, and evaluation pipeline fixed. Table~\ref{tab:ablations-v5} combines the cumulative component study with targeted temporal and JEPA controls. The cumulative path improves from 92.75 to 94.85 PDMS: temporal global-register attention, trajectory tokens, online token-level JEPA, and driving-video JEPA contribute complementary gains. 
The targeted ablations further show that in-backbone
global-register attention outperforms post-backbone
concatenation, compact-token prediction outperforms
patch-level prediction, and driving-domain pretraining
provides larger gains than generic V-JEPA initialization.
The online teacher and predictor are removed after training, whereas the frozen video branch remains active at inference.

\begin{table*}[t]
\centering
\caption{Ablation studies on NAVSIM-v1 under the matched 85k training setting.
$\Delta$ is measured relative to the control row of each study block.
Rows marked with $^\ast$ denote alternative comparison modules that are
evaluated only for ablation and are not used in the final ST-JEPA model.}
\label{tab:ablations-v5}
\scriptsize
\resizebox{\textwidth}{!}{
\begin{tabular}{llrr}
\hline
Study & Variant & PDMS & $\Delta$\text{ vs. control} \\
\hline
Cumulative & Reproduced DrivoR~\citep{kirby2026driving} baseline & 92.75 & -- \\
 & + temporal global-register attention & 93.23 & +0.48 \\
 & + in-backbone trajectory tokens & 93.55 & +0.80 \\
 & + online token-level JEPA and prompt & 94.08 & +1.33 \\
 & + driving-video JEPA and prompt & \textbf{94.85} & +2.10 \\
\hline
Temporal fusion & Reproduced DrivoR~\citep{kirby2026driving} baseline & 92.75 & -- \\
 & Post-backbone concatenation$^*$ & 93.01 & +0.26 \\
 & In-backbone global-register attention & \textbf{93.23} & +0.48 \\
\hline
Online JEPA & + in-backbone trajectory tokens & 93.55 & -- \\
& Patch-level target* & 93.70 & +0.15 \\
 & Scene/trajectory-token target & 93.88 & +0.33 \\
 & Token target + low-resolution prompt & \textbf{94.08} & +0.53 \\
\hline
Video JEPA & Token target + low-resolution prompt & 94.08 & - \\
 & Standard ViT-L* & 94.13 & +0.05 \\
 & Generic V-JEPA ViT-L* & 94.15 & +0.07 \\
 & Driving-video V-JEPA ViT-L & 94.65 & +0.57 \\
 & Driving-video V-JEPA + low-resolution prompt & \textbf{94.85} & +0.77 \\
\hline
\end{tabular}
}
\end{table*}

\subsection{Qualitative Comparison on NAVSIM}

\begin{figure}[t]
    \centering
    \includegraphics[width=\linewidth]{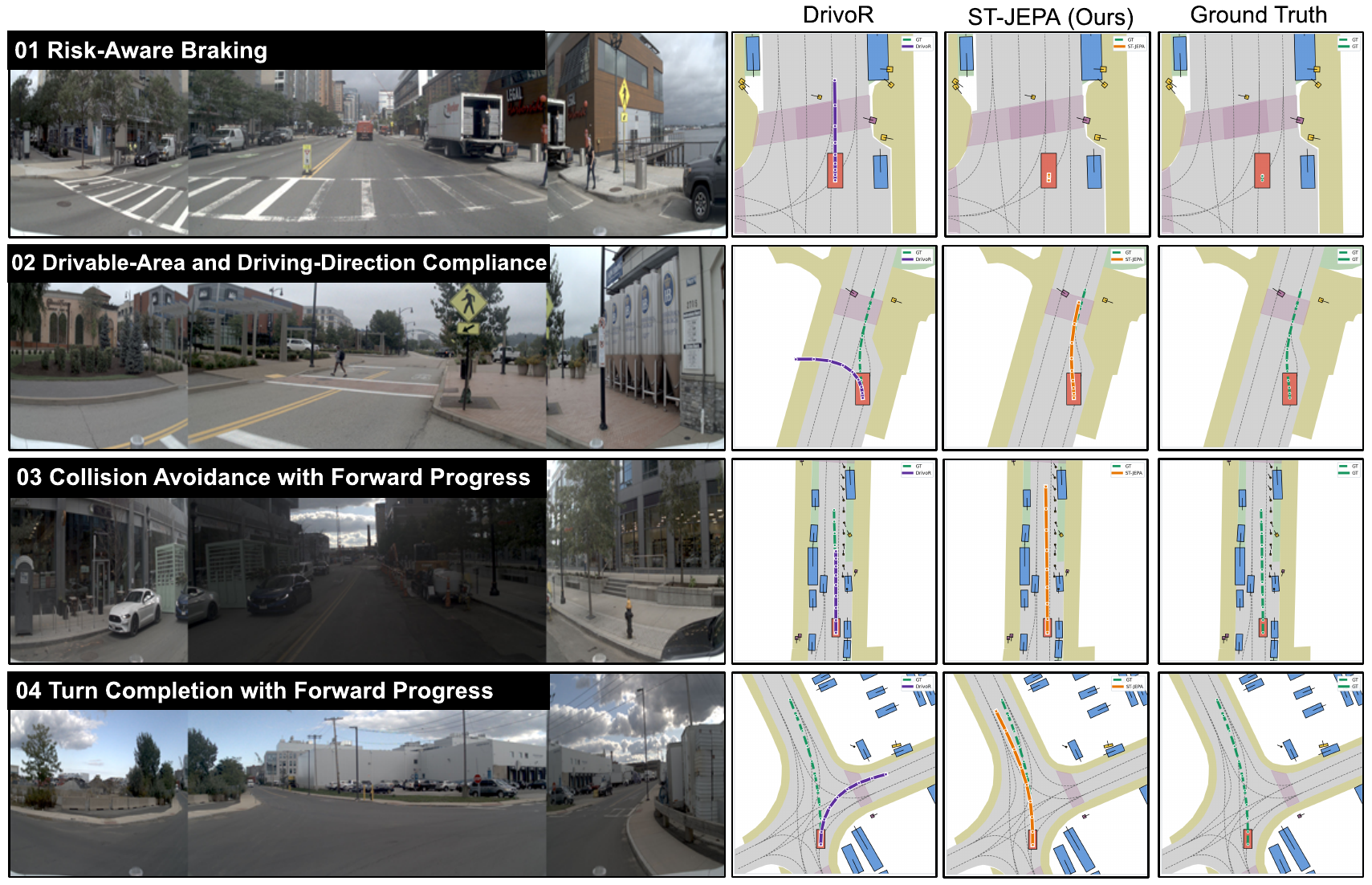}
    \caption{
    \textbf{Qualitative planning comparison on representative NAVSIM-v1 test scenes.}
    Each row shows one driving scenario. The left panel presents the current
    multi-camera RGB observation, followed by bird's-eye-view planning results
    from DrivoR, ST-JEPA, and the ground-truth future trajectory.
    The planning horizon is 4\,s with eight poses sampled at 0.5\,s intervals.
    Colored solid curves denote model predictions, while the dashed curve
    denotes the ground-truth trajectory.
    }
    \label{fig:qualitative_navsim}
\end{figure}

As shown in Fig.~\ref{fig:qualitative_navsim}, the examples illustrate how
ST-JEPA improves planning in situations that require temporal scene understanding
and explicit reasoning about road structure and driving constraints.
In the first row, ST-JEPA adopts a more conservative braking behavior in response
to a potential risk, whereas DrivoR continues with a substantially larger forward
displacement. In the second row, the DrivoR trajectory exhibits a pronounced
lateral deviation and fails to maintain the correct drivable area and road
direction. ST-JEPA remains aligned with the valid driving corridor and follows
the intended direction.
The third row highlights collision avoidance and effective progress.
While DrivoR generates a forward-extending trajectory, it fails to
jointly satisfy the requirements of collision avoidance and effective
progress. In contrast, ST-JEPA avoids potential collisions while
maintaining continuous forward motion.
The fourth row illustrates a turning scenario at an intersection.
Despite remaining within the drivable area, DrivoR incorrectly
turns into the right-hand branch. ST-JEPA instead executes the
intended left-forward turn and maintains smooth progress along
the subsequent road segment.

Overall, the qualitative results in Fig.~\ref{fig:qualitative_navsim} suggest
that ST-JEPA produces planning behaviors that better account for potential risks,
drivable-area constraints, road direction, and progress through turns.
Quantitative comparisons are reported separately using the NAVSIM metrics.

\subsection{HUGSIM Generalization}

We evaluate ST-JEPA zero-shot on the 345-scenario HUGSIM~\citep{zhou2025hugsim} test set without HUGSIM-specific fine-tuning. Table~\ref{tab:hugsim-v5} reports average Road Completion (RC) and HUGSIM Driving Score (HD-Score). ST-JEPA improves over DrivoR~\citep{kirby2026driving} by 2.1 RC points and 8.2 HD-Score points.

\begin{table}[t]
\centering
\caption{Zero-shot HUGSIM generalization. Higher is better.}
\label{tab:hugsim-v5}
\small
\begin{tabular}{lrr}
\hline
Method & RC-Avg & HD-Avg \\
\hline
VAD~\citep{jiang2023vad} & 31.4 & 13.4 \\
LTF~\citep{chitta2022transfuser} & 38.9 & 23.7 \\
UniAD~\citep{hu2023planning} & 45.9 & 32.7 \\
DrivoR~\citep{kirby2026driving} & 49.8 & 35.7 \\
\textbf{ST-JEPA (Ours)} & \textbf{51.9} & \textbf{43.9} \\
\hline
\end{tabular}
\end{table}

\section{Conclusion}

We present ST-JEPA, a temporal scene--trajectory representation learning framework with two key designs: scene--trajectory encoding and JEPA-enhanced representation learning. The online token-level objective regularizes the planner bottleneck during training, while the driving-video JEPA features provide complementary spatiotemporal information; both are integrated without changing the trajectory-decoder interface.

Across NAVSIM-v1 training scales, ST-JEPA reaches 95.37 PDMS, obtains 91.8 EPDMS on NAVSIM-v2 Test, and improves zero-shot transfer on HUGSIM over DrivoR. Under the corresponding benchmark protocols, these results establish state-of-the-art performance across the reported NAVSIM-v1, NAVSIM-v2, and HUGSIM comparisons. They support aligning temporal visual encoding and latent representation learning with planning tokens to improve compact representations for end-to-end driving.

\subsection*{Declaration of Dataset and Code Usage}

This paper uses the
\href{https://waymo.com/open/}{Waymo Open Dataset},
the \href{https://www.nuscenes.org/}{nuScenes dataset},
and the \href{https://github.com/OpenDriveLab/OpenScene}{OpenScene codebase}.
We confirm that these datasets and the codebase have been
used exclusively for academic research purposes and have
not been used for any commercial activities.

\subsection*{AI use statement}
We used LLMs to help draft, edit, and polish portions of the manuscript, including improving clarity, organization, and presentation. We have reviewed and verified all technical content, experimental results, analyses, and claims. We take full responsibility for the paper's content.

\subsection*{Reproducibility statement}
We describe the model architecture, training objectives, and evaluation protocols in the main paper. Additional implementation details, along with the complete source code and training/inference configurations, will be made publicly available in a future update upon publication.

\bibliography{iclr2027_conference}
\bibliographystyle{iclr2027_conference}

\clearpage

\end{document}